\documentclass[pdflatex,sn-mathphys-num,iicol]{sn-jnl}

\usepackage{amsmath,amssymb,booktabs,graphicx,multirow}
\usepackage{algorithm}
\usepackage{algpseudocode}

\begin{document}

\title[Drones are lines]{Drones are lines: a training-free geometric prior for real-time tiny UAV segmentation in event streams}


\author*{\fnm{Ahmed} \sur{Tabia}}\email{ahmed.tabia@esiee.fr}
\affil{\orgname{ESIEE Paris, Universit\'e Gustave Eiffel}, \country{France}}

\abstract{Event cameras are attractive for anti-UAV surveillance thanks to their microsecond latency and high dynamic range, but drones that cover only a few pixels remain hard to segment: their events are rare and mixed with background activity and sensor noise. We observe that, in the spatio-temporal $(x,y,t)$ space, the events generated by a tiny moving drone are organised along a one-dimensional curve, whereas non-target events are scattered or spread over surfaces. We turn this observation into a training-free geometric prior: for every event, the eigenvalues of its local neighbourhood covariance give linearity, planarity and scattering scores. On the EV-UAV benchmark, linearity alone separates target from non-target events with an AUC of 0.966, and simply thresholding it, without any learning, reaches 56.0\% IoU. Injected as three extra input channels into a plain PointNet of 0.23\,M parameters, the prior raises event-level IoU from 51.3\% to 78.6\% ($\pm$1.7, three seeds) at an unchanged network cost of about 1\,ms per 4096 events. The complete pipeline processes the event stream about five times faster than it is produced on a single CPU core and a mid-range GPU.}


\maketitle
\section{Introduction}\label{sec:intro}
Small unmanned aerial vehicles (UAVs) raise growing security concerns around airports, critical infrastructures and public events. Detecting them with conventional cameras is difficult: drones are small, fast and frequently observed against the sky or under extreme lighting, which produces motion blur and saturation. Event cameras asynchronously report per-pixel brightness changes with microsecond resolution, high dynamic range and low power consumption~\cite{gallego2022survey}, which makes them well suited to real-time surveillance and has motivated recent event-based drone datasets~\cite{magrini2025fred,chen2025evuav}.

The EV-UAV benchmark~\cite{chen2025evuav} made the task concrete. Targets average only $6.8\times5.4$ pixels, and annotations are given per event, so that detection becomes the segmentation of target events inside a sparse spatio-temporal point cloud. The baseline released with the benchmark, EV-SpSegNet, relies on sparse 3D convolutions and a spatio-temporal correlation loss~\cite{chen2025evuav}, and the recent PointEvent accumulates motion evidence along serialised points~\cite{wu2026pointevent}. These networks learn the local structure of target trajectories from data.

In this paper we argue that a large part of this structure does not need to be learned. A tiny drone behaves like a moving point; the events it triggers therefore lie along a curve in $(x,y,t)$. Background activity and sensor noise do not share this property. The difference is captured by the eigenvalues of the covariance of each event's neighbourhood, a descriptor well known in LiDAR point cloud analysis~\cite{weinmann2015semantic}, but not exploited so far for event-based tiny object detection. The prior has no parameters, is cheap to compute, and can be plugged into any point-based network.

\begin{figure*}[t]
\centering
\includegraphics[width=\textwidth]{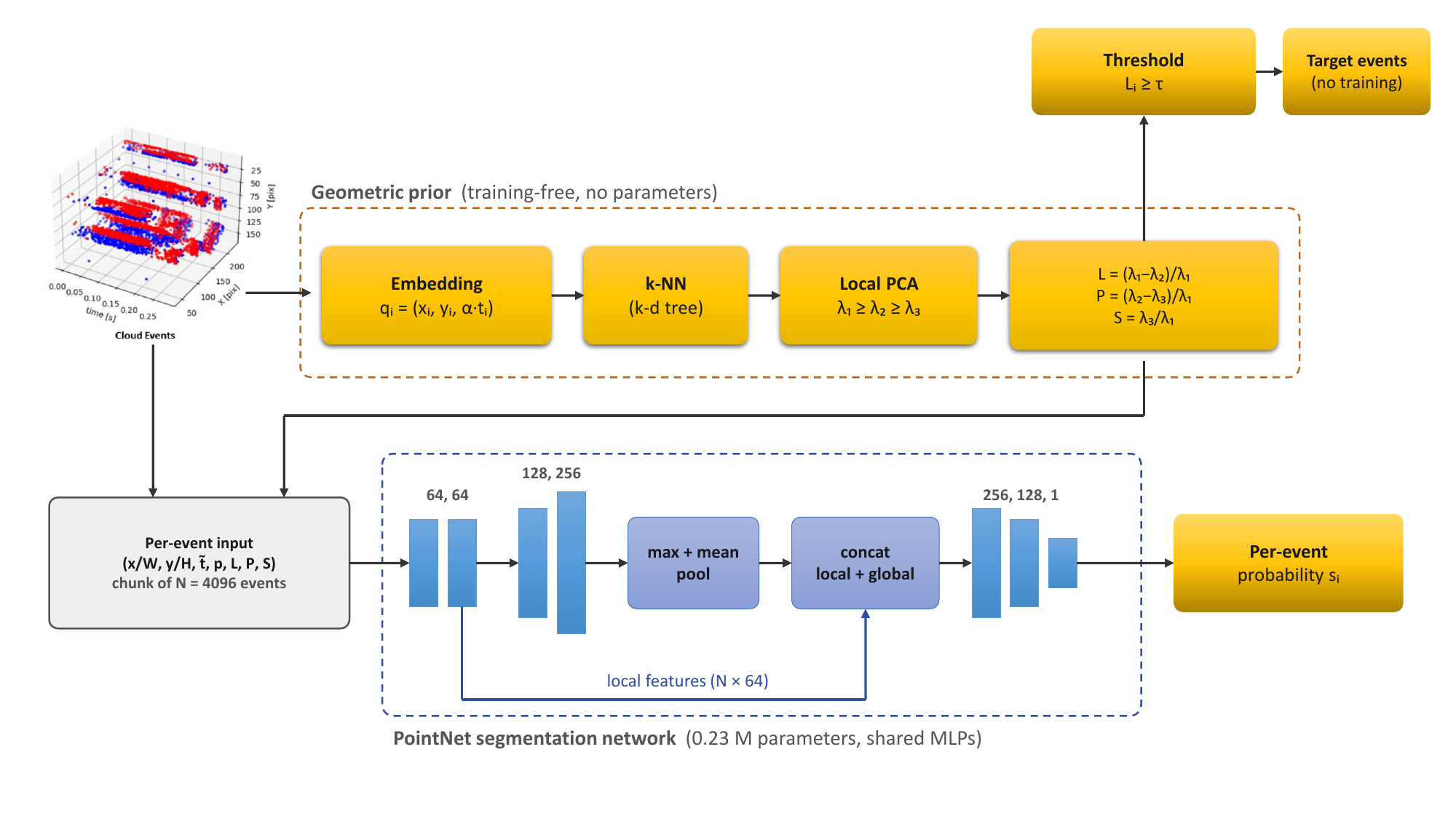}
\caption{Overview of the method. Top: the geometric prior embeds each event in $(x,y,\alpha t)$, gathers its $k$ nearest neighbours and derives linearity $L$, planarity $P$ and scattering $S$ from the eigenvalues of their covariance; it has no parameters. Thresholding $L$ gives a training-free segmentation. Bottom: in LineNet-Ev, $(L,P,S)$ are concatenated to the normalised coordinates and polarity of each event, and a PointNet segmentation network predicts a per-event target probability from local features and a global descriptor obtained by max and mean pooling.}
\label{fig:arch}
\end{figure*}

Fig.~\ref{fig:arch} gives an overview of the method. Our contributions are the following:
\begin{itemize}
\item We show that the local dimensionality of event neighbourhoods is a strong, training-free cue for tiny UAVs: linearity alone reaches an AUC of 0.966 on EV-UAV, and we identify the spatio-temporal scale at which this holds (Sect.~\ref{sec:analysis}).
\item We show that this cue can be used without any learning: thresholding linearity reaches 56.0\% IoU on the EV-UAV test set, and keeping the 10\% most linear events retains 70\% of the target events.
\item We propose LineNet-Ev, which injects the prior into a plain PointNet~\cite{qi2017pointnet}. The prior provides the local context that PointNet lacks by design and improves IoU by 27.3 points at identical network size and latency (Sect.~\ref{sec:method}).
\item We report a careful evaluation on the official split (three seeds, model selection on validation only) together with a timing analysis of the complete pipeline (Sect.~\ref{sec:exp}).
\end{itemize}

\section{Related work}\label{sec:related}
\subsection{Event-based object detection}
Most event-based detectors convert the stream into dense tensors (event frames, voxel grids) processed by CNNs or transformers, as in RVT~\cite{gehrig2023rvt}. To reduce the cost of attention on sparse data, SAST~\cite{peng2024sast} and SMamba~\cite{yang2025smamba} sparsify tokens adaptively, and EGSST~\cite{wu2024egsst} combines graph and transformer modules. These methods target automotive objects that span tens to hundreds of pixels; on EV-UAV, RVT and SAST obtain 43.2\% and 34.3\% IoU respectively~\cite{chen2025evuav}.

\subsection{Point-based event processing}
Treating events as a 3D point cloud preserves their sparsity and temporal precision. PointNet-like encoders have been used for flying-object recognition~\cite{magrini2025evflying} and camera relocalisation~\cite{tabia2026eipnetleveraginginertialmeasurements}, and spiking variants exist~\cite{ren2024spikepoint}. For tiny UAVs, EV-SpSegNet~\cite{chen2025evuav} segments the event cloud with sparse convolutions, and PointEvent~\cite{wu2026pointevent} accumulates motion evidence along serialised events with only 0.06\,M parameters.

\subsection{Geometric features of point clouds}
Eigenvalue-based features (linearity, planarity, scattering) are classical in LiDAR scene analysis~\cite{weinmann2015semantic}. We transfer them to the $(x,y,t)$ event space, where the time axis gives them a direct physical meaning: linearity measures how much a neighbourhood looks like a single moving point.

\section{Method}\label{sec:method}

\subsection{Event point cloud}
An event stream is a set $\mathcal{E}=\{e_i=(x_i,y_i,t_i,p_i)\}$ of pixel coordinates, timestamps and polarities. We embed each event in a metric space as
\begin{equation}
\mathbf{q}_i=(x_i,\;y_i,\;\alpha\,t_i),
\end{equation}
where $t_i$ is in milliseconds and $\alpha$ (pixels per millisecond) sets how time compares to space.

\subsection{Local dimensionality prior}
For each event, let $\mathcal{N}_k(i)$ be its $k$ nearest neighbours in this space and $\lambda_1\geq\lambda_2\geq\lambda_3\geq0$ the eigenvalues of their covariance matrix. Following~\cite{weinmann2015semantic}, we compute
\begin{equation}
L_i=\frac{\lambda_1-\lambda_2}{\lambda_1},\qquad
P_i=\frac{\lambda_2-\lambda_3}{\lambda_1},\qquad
S_i=\frac{\lambda_3}{\lambda_1},
\end{equation}
which indicate whether the neighbourhood is one-, two- or three-dimensional. A tiny drone is a moving point, so its events form a thin tube around a curve and get a high $L$. A moving edge sweeps a surface (high $P$), and uncorrelated noise is isotropic (high $S$). The prior has no learnable parameters: it only requires a $k$-d tree query and a batch of $3\times3$ symmetric eigendecompositions.

The scale matters. The target is not a mathematical point but a blob of a few pixels; its neighbourhood looks isotropic when it is too small, and only becomes linear once it extends far enough along the trajectory. We therefore select $k$ and $\alpha$ on training sequences only (Sect.~\ref{sec:analysis}) and keep them fixed: $k=64$ and $\alpha=0.1$\,px/ms, i.e.\ 10\,ms count as one pixel.

\subsection{Training-free segmentation}
The simplest use of the prior is a threshold: an event is labelled as target if $L_i\geq\tau$. The threshold $\tau$ is chosen on the validation set (Sect.~\ref{sec:exp}).

\subsection{LineNet-Ev}
Sequences are cut into chunks of $N=4096$ consecutive events. Each event is described by $(x/W,\;y/H,\;\tilde t,\;p)$, where $W\times H$ is the sensor resolution and $\tilde t\in[0,1]$ the time normalised within the chunk, concatenated with $(L,P,S)$. We use a PointNet segmentation network~\cite{qi2017pointnet}: two shared MLP layers (64, 64) give per-event features; two further layers (128, 256) followed by max and mean pooling give a global descriptor; a head (256, 128, 1) with dropout predicts a per-event target probability from the concatenation of local and global features. PointNet has no notion of neighbourhood; the prior supplies exactly this missing local information. The network has 0.23\,M parameters, the prior adds three input channels and no parameter.

To cope with the extreme class imbalance (2.9\% of target events in the training set), we minimise a weighted binary cross-entropy, with a positive weight $\min(n_{neg}/n_{pos},20)$, plus a soft Dice loss.

\begin{algorithm}[t]
\caption{LineNet-Ev: event-level segmentation of tiny UAVs}
\label{alg:pipeline}
\begin{algorithmic}[1]
\Require events $\{(x_i,y_i,t_i,p_i)\}_{i=1}^{M}$ sorted by time; $k$, $\alpha$, $N$; network $f_\theta$ or threshold $\tau$
\Ensure target score $s_i\in[0,1]$ for every event
\State $\mathbf{q}_i \gets (x_i,\,y_i,\,\alpha\, t_i)$ for all $i$ 
\State Build a $k$-d tree $\mathcal{T}$ on $\{\mathbf{q}_i\}$
\For{$i=1$ \textbf{to} $M$} \Comment{prior}
  \State $\mathcal{N}_k(i) \gets$ $k$ nearest neighbours of $\mathbf{q}_i$ in $\mathcal{T}$
  \State $\mathbf{C}_i \gets$ covariance of $\{\mathbf{q}_j\}_{j\in\mathcal{N}_k(i)}$
  \State $\lambda_1\geq\lambda_2\geq\lambda_3 \gets$ eigenvalues of $\mathbf{C}_i$
  \State $L_i \gets \frac{\lambda_1-\lambda_2}{\lambda_1}$;\; $P_i \gets \frac{\lambda_2-\lambda_3}{\lambda_1}$;\; $S_i \gets \frac{\lambda_3}{\lambda_1}$
\EndFor
\If{training-free mode}
  \State $s_i \gets [L_i\geq\tau]$ for all $i$; \Return $\{s_i\}$
\EndIf
\For{each chunk $\mathcal{C}$ of $N$ events} \Comment{learned} 
  \State $\tilde t_i \gets (t_i-t_{\min})/(t_{\max}-t_{\min})$ for $i\in\mathcal{C}$
  \State $\mathbf{u}_i \gets (x_i/W,\; y_i/H,\; \tilde t_i,\; p_i,\; L_i,\; P_i,\; S_i)$
  \State $\{s_i\}_{i\in\mathcal{C}} \gets \sigma\big(f_\theta(\{\mathbf{u}_i\}_{i\in\mathcal{C}})\big)$ 
\EndFor
\State \Return $\{s_i\}$ \Comment{target if $s_i\geq\tau'$}
\end{algorithmic}
\end{algorithm}

Algorithm~\ref{alg:pipeline} summarises the complete pipeline. Building the $k$-d tree costs $O(M\log M)$ and the neighbour queries $O(Mk\log M)$; the eigendecomposition of a $3\times3$ matrix has constant cost, so the prior is $O(Mk\log M)$ overall. The network is a stack of shared per-event layers and a global pooling, hence linear in the number of events, $O(M)$. Both stages process each chunk independently, which bounds memory and latency.

\section{Experiments}\label{sec:exp}
\subsection{Dataset and protocol}
EV-UAV~\cite{chen2025evuav} contains 147 sequences recorded with a DAVIS346 sensor ($346\times260$ pixels), split into 99 training, 24 validation and 24 test sequences. Sequences last about 8\,s. The training set contains 9.3\,M events, of which 2.9\% belong to targets; the test set contains 2.1\,M events (3.4\% targets).

All models are trained on the training set. The checkpoint and the decision threshold are selected on the validation set, and the test set is evaluated once. Every learned model is trained with three seeds (42, 1337, 2024); we report mean $\pm$ standard deviation. The scale parameters $(k,\alpha)$ are selected on training sequences only.

\subsubsection{Metrics}
We compute event-level IoU $=TP/(TP+FP+FN)$ and ACC $=TP/(TP+FN)$ over all test events, where TP, FP and FN count target events correctly predicted, non-target events predicted as target, and missed target events. To compare our own variants, we also report a probability of detection $P_d$ and a false-alarm rate $F_a$ defined as follows: the stream is cut into 50\,ms slices, and a target is detected in a slice if at least one predicted event falls in its ground-truth bounding box enlarged by 3 pixels; $F_a$ is the number of events predicted as target outside every box, divided by the total number of events ($\times10^{-4}$). These two definitions follow common practice in small-target detection but are not guaranteed to match the implementation of~\cite{chen2025evuav}; we therefore compare with published methods on IoU and ACC only.

\subsubsection{Implementation details}
Adam with learning rate $10^{-3}$, cosine decay, weight decay $10^{-4}$, gradient clipping at 1, batches of 16 chunks, 40 epochs, random horizontal flips. Training takes about 10\,s per epoch on a single NVIDIA T4 GPU. The prior is computed with SciPy's $k$-d tree and NumPy on the CPU.

\subsection{Is a tiny drone a line?}\label{sec:analysis}
\begin{figure*}[t]
\centering
\includegraphics[width=\textwidth]{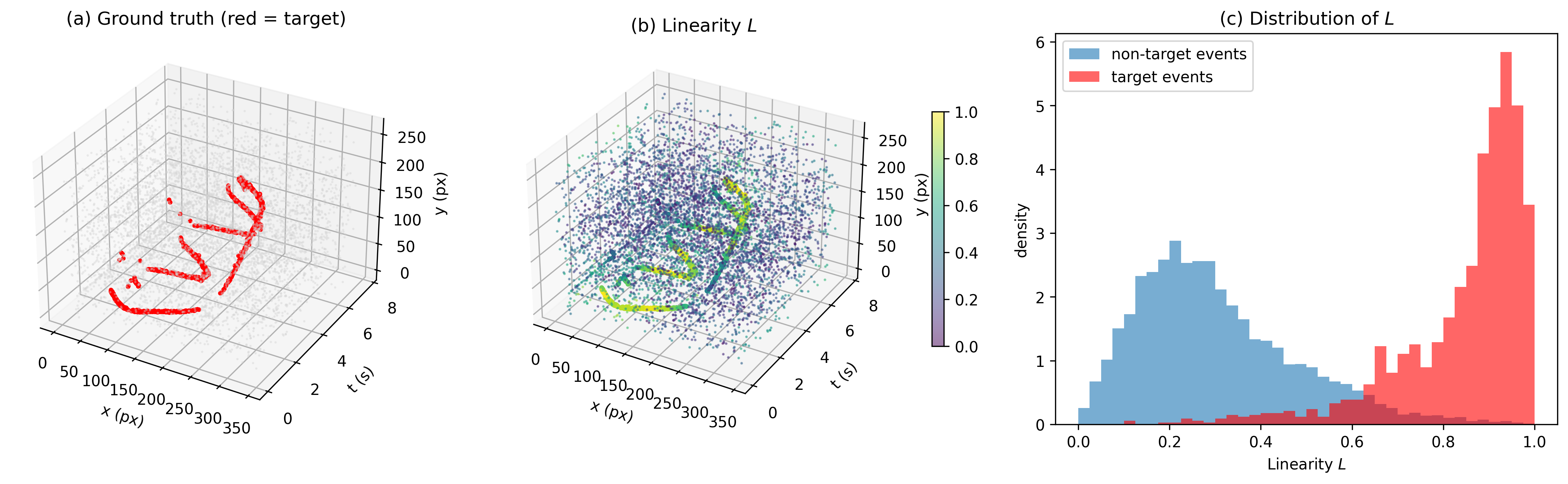}
\caption{(a) Events of a training sequence in $(x,t,y)$, target events in red. (b) The same events coloured by linearity $L$. (c) Distribution of $L$ for target and non-target events ($k=64$, $\alpha=0.1$\,px/ms). Linearity is high along the whole trajectory and only decreases at sharp turns, which explains the tail of the target distribution towards intermediate values.}
\label{fig:hist}
\end{figure*}

We analyse 30 training sequences. They contain between $7.5\times10^3$ and $2.8\times10^5$ events, of which 1--32\% belong to the target. Fig.~\ref{fig:hist} shows the distribution of linearity for target and non-target events: non-target events peak around $L\approx0.2$, while target events concentrate between 0.7 and 0.95. Pooled over all events, the AUC of $L$ as a target score is 0.966 (median per sequence 0.983); only one sequence, with 1\% of target events, falls below 0.8.

Table~\ref{tab:scale} shows that the cue depends on scale. Short neighbourhoods with a strong time weight ($k=16$, $\alpha=3$) give an AUC of 0.70, because the target blob looks isotropic. Larger neighbourhoods that extend along time ($k=64$, $\alpha=0.1$) give the best separation. Scattering is almost as discriminative as linearity (AUC of $-S$: 0.953), whereas planarity is weaker (AUC of $-P$: 0.820): in EV-UAV, recorded mostly with a static camera, non-target events are dominated by scattered noise rather than by moving edges.

\begin{table}[t]
\centering\footnotesize
\caption{Mean AUC of linearity $L$ as a target-event score over 30 training sequences, for neighbourhood sizes $k$ and time scales $\alpha$ (px/ms).}
\label{tab:scale}
\begin{tabular}{lcccc}
\toprule
 & $\alpha=0.1$ & $0.3$ & $1.0$ & $3.0$ \\
\midrule
$k=16$ & 0.784 & 0.880 & 0.843 & 0.702 \\
$k=32$ & 0.929 & 0.935 & 0.838 & 0.653 \\
$k=64$ & \textbf{0.961} & 0.922 & 0.805 & 0.622 \\
\bottomrule
\end{tabular}
\end{table}

\subsubsection{Event selection}
\begin{figure}[t]
\centering
\includegraphics[width=\linewidth]{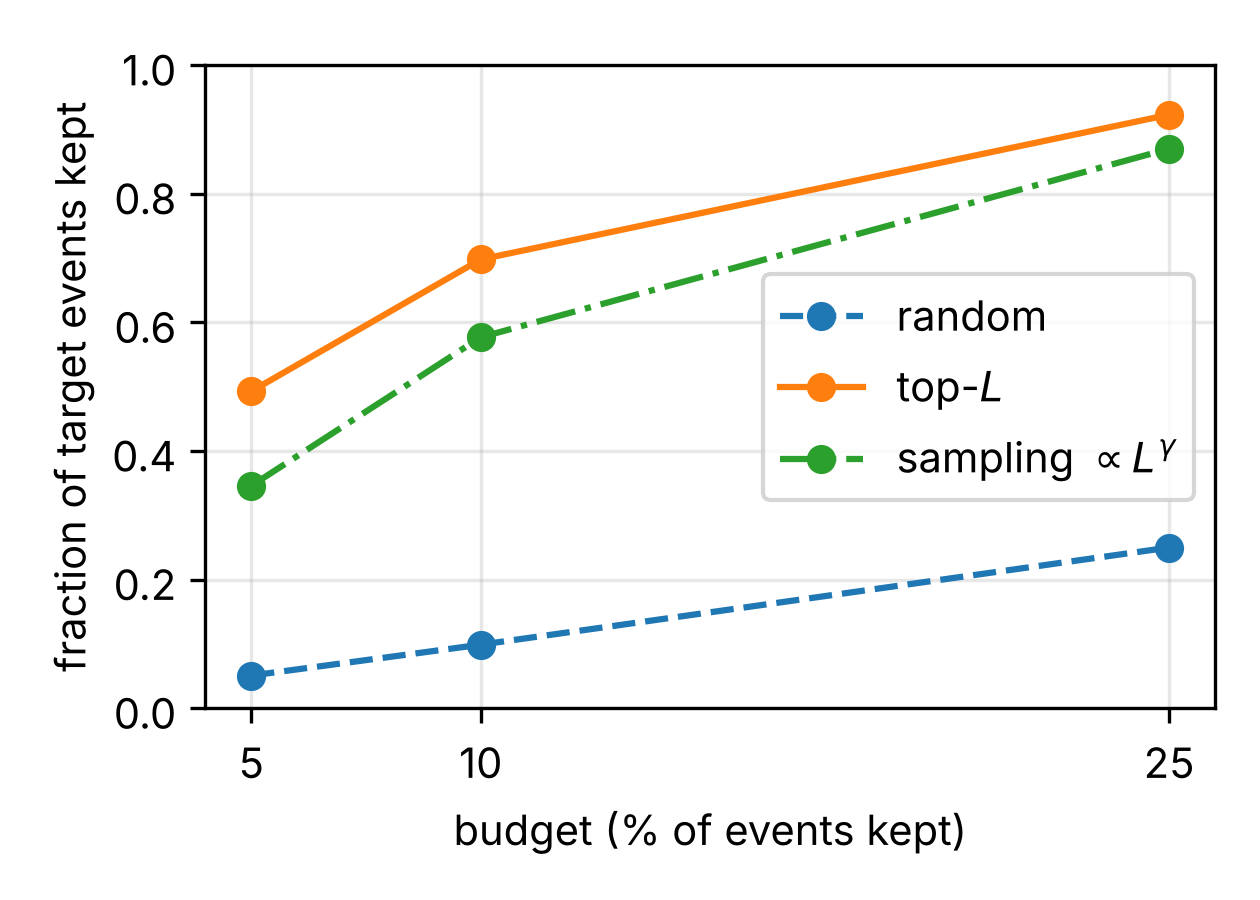}
\caption{Fraction of target events kept when only a given percentage of the events is retained: random sampling, the most linear events (top-$L$), and sampling with probability $\propto L^\gamma$.}
\label{fig:retention}
\end{figure}

The prior can also discard events before any processing. Keeping the 5, 10 and 25\% most linear events retains 49, 70 and 92\% of the target events, against 5, 10 and 25\% for random sampling (Fig.~\ref{fig:retention}). At a 10\% budget, the target is thus enriched seven times, which can reduce the load of any downstream detector.

\subsection{Comparison with the state of the art}
Table~\ref{tab:main} compares our models with published results on the EV-UAV test set. Without any learning, the linearity threshold reaches 56.0\% IoU, on par with EV-SpSegNet (55.2\%) and above all dense and point-based baselines evaluated in~\cite{chen2025evuav}. LineNet-Ev reaches 78.6\% IoU and 88.0\% ACC with a low variance across seeds, which is competitive with the most recent method, PointEvent~\cite{wu2026pointevent}. PointEvent remains smaller (0.06\,M parameters against 0.23\,M); our contribution is not the network, which is a standard PointNet, but the prior, which could equally be added to the input of PointEvent or EV-SpSegNet.

\begin{table*}[t]
\centering\small
\caption{IoU and ACC (\%) on the EV-UAV test set. $^\dagger$: results reported in~\cite{chen2025evuav}; $^\ddagger$: reported in~\cite{wu2026pointevent}. Our learned models: mean $\pm$ std over three seeds.}
\label{tab:main}
\begin{tabular}{llccc}
\toprule
Method & Rep. & IoU & ACC & Params \\
\midrule
RVT$^\dagger$~\cite{gehrig2023rvt} & Voxel & 43.21 & 51.38 & 9.9\,M \\
SAST$^\dagger$~\cite{peng2024sast} & Voxel & 34.31 & 40.22 & 18.5\,M \\
KPConv$^\dagger$ & Points & 48.19 & 57.28 & 50.1\,M \\
RandLA-Net$^\dagger$ & Points & 50.32 & 59.29 & 1.2\,M \\
EV-SpSegNet$^\dagger$~\cite{chen2025evuav} & Points & 55.18 & 65.02 & 4.0\,M \\
PointEvent$^\ddagger$~\cite{wu2026pointevent} & Points & 75.56 & 81.61 & 0.06\,M \\
\midrule
$L$ threshold (ours) & Points & 56.02 & 70.83 & 0 \\
LineNet-Ev (ours) & Points & \textbf{78.64}$\pm$1.70 & \textbf{87.99}$\pm$0.71 & 0.23\,M \\
\bottomrule
\end{tabular}
\end{table*}

\subsection{Ablation: what does the prior bring?}
Table~\ref{tab:ablation} isolates the effect of the prior. The same PointNet, trained with the same protocol and seeds, obtains 51.3\% IoU without the prior and 78.6\% with it, a gain of 27.3 points. The gain affects all metrics: ACC rises by 21.3 points, $P_d$ by 8.0 points, and false alarms are divided by 2.8. The training loss is also markedly lower with the prior (0.36 against 0.81 after 40 epochs), showing that the task becomes easier to fit when local geometry is given explicitly.

\begin{table*}[t]
\centering\small
\caption{Ablation on the EV-UAV test set (mean $\pm$ std over three seeds). $P_d$ and $F_a$ follow the protocol of Sect.~\ref{sec:exp}.}
\label{tab:ablation}
\begin{tabular}{lcccc}
\toprule
Method & IoU & ACC & $P_d$ & $F_a$ ($10^{-4}$) \\
\midrule
$L$ threshold & 56.02 & 70.83 & 83.96 & 88.02 \\
PointNet $(x,y,t,p)$ & 51.34$\pm$0.26 & 66.73$\pm$2.04 & 87.30$\pm$1.37 & 100.2$\pm$12.1 \\
+ prior $(L,P,S)$ & \textbf{78.64}$\pm$1.70 & \textbf{87.99}$\pm$0.71 & \textbf{95.30}$\pm$0.17 & \textbf{35.3}$\pm$6.8 \\
\bottomrule
\end{tabular}
\end{table*}

\begin{figure*}[t]
\centering
\includegraphics[width=\textwidth]{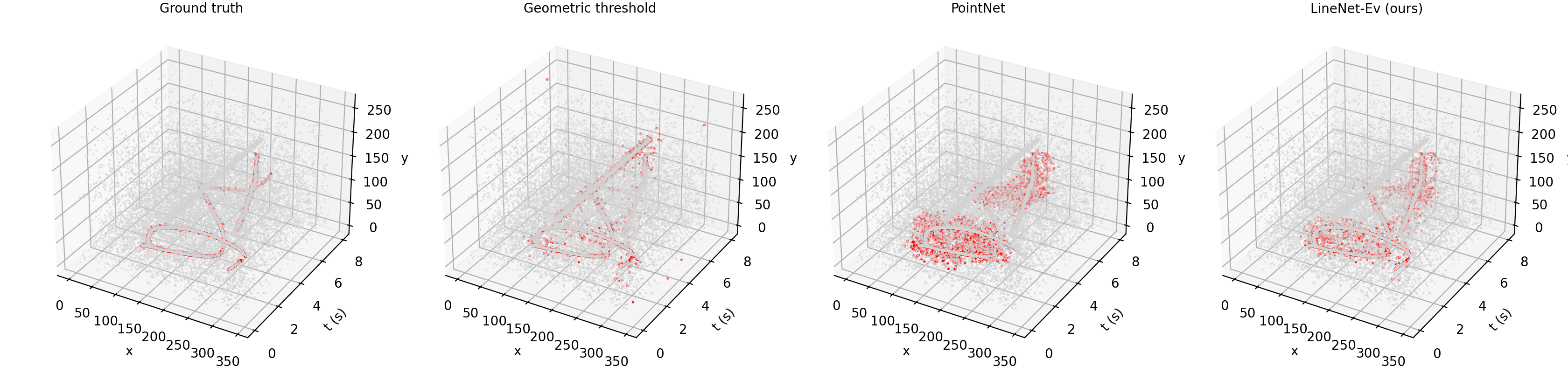}
\caption{Qualitative results on a test sequence in $(x,t,y)$. Grey: all events; red: events labelled as target (ground truth, first panel) or predicted as target by each method (other panels).}
\label{fig:qual}
\end{figure*}

Fig.~\ref{fig:qual} illustrates the behaviour of the three approaches on a test sequence. The threshold follows the drone trajectory but misses part of its events and also fires on another straight, slowly moving structure; PointNet without prior locates the target only coarsely and produces a halo of false alarms around the trajectory; LineNet-Ev combines the precision of the local cue with the context learned by the network.

\subsection{Runtime}\label{sec:runtime}
Table~\ref{tab:time} reports the cost of each stage for one chunk of 4096 events. The network runs in 0.95\,ms on a T4 GPU, the same as without the prior since only the first layer changes. The prior, computed with an unoptimised single-threaded SciPy implementation, takes 65.6\,ms. On EV-UAV, events arrive at about $1.2\times10^4$ per second on average (9.3\,M events over 99 sequences of 7.9\,s), so a chunk of 4096 events covers about 344\,ms of stream. The complete pipeline therefore runs about five times faster than real time. Since the $k$-NN query dominates the cost, a GPU implementation or an incremental neighbourhood update would further reduce it.

\begin{table}[t]
\centering\footnotesize
\caption{Processing time per chunk of 4096 events (about 344\,ms of stream on average on EV-UAV).}
\label{tab:time}
\begin{tabular}{lcc}
\toprule
Stage & Hardware & ms \\
\midrule
Prior ($k$-NN + eig.) & CPU (1 core) & 65.6 \\
PointNet + prior & T4 GPU & 0.95 \\
PointNet, no prior & T4 GPU & 0.98 \\
\midrule
Total LineNet-Ev & & 66.6 \\
\bottomrule
\end{tabular}
\end{table}

\section{Discussion and limitations}\label{sec:discussion}
\subsection{Motion assumption}
The prior relies on target motion: a hovering drone produces few events and no clear trajectory, a limitation shared by event-only methods~\cite{chen2025evuav}. Conversely, other objects moving along straight paths (birds, distant vehicles) also have a high linearity, which explains the false alarms of the threshold; the learned network removes most of them.

\subsection{Sharp turns}
Linearity decreases where the drone changes direction abruptly, since the neighbourhood then spans two trajectory segments (Fig.~\ref{fig:hist}b). The learned network compensates for most of these cases through the global context.

\subsection{Scale}
The scale $(k,\alpha)$ is tied to target size and speed. It was selected once on training sequences and transferred without change to the test set, but different sensors or ranges may require a new selection; a multi-scale prior is a natural extension.

\subsection{Causality}
Neighbourhoods include events slightly before and after each event, as in the other methods evaluated on EV-UAV, which segment whole sequences. A causal variant restricted to past events would introduce a latency equal to the temporal extent of the neighbourhood.

\subsection{Training stability}
The validation IoU of the PointNet models fluctuates strongly between epochs, with or without the prior, which we attribute to batch-normalisation statistics on highly unbalanced chunks. Model selection on the validation set makes the final results stable across seeds (standard deviation 1.7 points), but more robust normalisation is left for future work.

\subsection{Evaluation}
$P_d$ and $F_a$ were computed with our own implementation, and published numbers for these two metrics are not directly comparable; IoU and ACC, which have an unambiguous event-level definition, support the comparison with published methods.

\section{Conclusion}\label{sec:conclusion}
We showed that tiny drones leave a simple signature in event streams: their events are locally one-dimensional in $(x,y,t)$. A training-free eigenvalue descriptor captures this signature. Thresholding it matches the accuracy of the EV-UAV baseline without any training, and adding it to a plain PointNet raises IoU from 51.3\% to 78.6\% at unchanged network cost, within a pipeline that runs about five times faster than real time. Explicit geometric priors thus remain a cheap and effective complement to learned representations for real-time event-based detection of tiny targets. Future work will address a GPU implementation of the prior, a causal variant for online operation, and its integration into other point-based detectors.

\backmatter

\section*{Declarations}
\begin{itemize}
\item \textbf{Funding:} No funding was received for this work.
\item \textbf{Competing interests:} The author has no competing interests to declare.
\item \textbf{Data availability:} EV-UAV is publicly available~\cite{chen2025evuav}.
\item \textbf{Code availability:} Code will be made publicly available upon acceptance.
\end{itemize}

\bibliography{sn-bibliography}


\end{document}